\documentclass[journal]{IEEEtran}
\usepackage{amsmath,amssymb,amsthm,bm}
\usepackage{microtype}
\usepackage{cite}
\usepackage{booktabs}
\usepackage{graphicx}
\usepackage[dvipsnames,svgnames]{xcolor}
\usepackage{algorithm}
\usepackage{array}
\usepackage{float}
\usepackage{eso-pic}
\usepackage[noend]{algpseudocode}

\usepackage{enumitem}
\setlist{nosep,leftmargin=*}
\usepackage[colorlinks=true,linkcolor=MidnightBlue,citecolor=MidnightBlue,urlcolor=MidnightBlue]{hyperref}

\newtheorem{definition}{Definition}

\newcommand{\KL}{D_{\mathrm{KL}}}
\newcommand{\E}{\mathbb{E}}
\newcommand{\bel}{b}
\newcommand{\gexp}{g^{\ast}}
\newcommand{\ghat}{\hat g}
\algrenewcommand\algorithmiccomment[1]{\hfill{\color{DimGray}$\triangleright$ #1}}

\title{Monitoring Task Information Acquisition from Hindsight Outcomes}

\author{Dimitris Panagopoulos, Adolfo Perrusqu\'{i}a, and Weisi Guo%
\thanks{The authors are with the Faculty of Engineering and Applied Sciences, Cranfield University, Cranfield, MK43 0AL, United Kingdom (e-mail: d.panagopoulos@cranfield.ac.uk; adolfo.perrusquia-guzman@cranfield.ac.uk; weisi.guo@cranfield.ac.uk). Corresponding authors: Dimitris Panagopoulos and Adolfo Perrusqu\'{i}a.}}

\begin{document}
\AddToShipoutPictureFG*{%
  \AtPageUpperLeft{\raisebox{-1.45cm}{\makebox[\paperwidth]{%
    \fcolorbox{BrickRed}{white}{\parbox{0.9\paperwidth}{\centering\footnotesize\bfseries
    This work has been submitted to the IEEE for possible publication. Copyright may be transferred without notice, after which this version may no longer be accessible.}}}}}}

\maketitle

\begin{abstract}
Autonomous agents gather observations to establish unknown task answers, yet behavioural signals such as repetition and novelty are unreliable indicators of whether those observations remain informative. Measuring task information directly typically requires an observation likelihood model, which may be unavailable. We propose the \emph{resolver}, an external monitor that learns to measure information acquisition from completed episodes whose answers become known in hindsight. A sequential predictor estimates the answer distribution from observation histories, and the monitor accumulates the Kullback--Leibler divergence between successive predictions to detect periods of low information acquisition while the answer remains open. We evaluate the resolver in controlled search tasks and on recorded navigation trajectories. With exact beliefs, we demonstrate that signed statistics of net belief change cancel under conflicting evidence and raise false stall alarms, whereas accumulated Kullback--Leibler divergence does not. With learned beliefs, our measure tracks exact expected information gain and, while the answer remains open, ranks stalled periods above productive ones more accurately than the evaluated behavioural and rule-based monitors. Finally, alarm thresholds calibrated without stall annotations remain conservative and miss some stalls, making reliable calibration the primary remaining limitation.
\end{abstract}

\begin{IEEEkeywords}
Information acquisition, autonomous agents, execution monitoring, hindsight learning.
\end{IEEEkeywords}

\section{Introduction}

Autonomous agents often gather observations over many steps to establish an unknown task answer~\cite{kaelbling1998planning, bajcsy2018revisiting, wang2026igpo}. While the answer remains open, it is important to determine whether incoming observations continue to provide information about it. Otherwise, information acquisition may have stalled, leaving the agent to consume its action budget without informational progress~\cite{george2026futile, zou2026t3}.

\begin{figure}
    \centering
    \includegraphics[width=\linewidth]{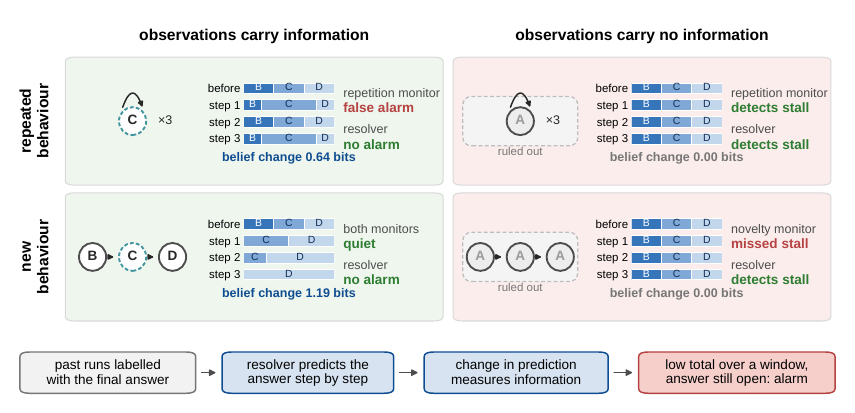}
    \caption{Repetition and informativeness are distinct. Columns indicate whether observations provide information about the task answer, while rows indicate whether the agent repeats its behaviour. Circles denote observations, a dashed circle marks a noisy source, and grey marks a candidate already ruled out. The bars show predicted answer distributions after successive observations. A repetition monitor can flag the informative sequence in the upper left, while a novelty monitor can miss the uninformative sequence in the lower right, where new observations concern an excluded candidate. The strip below the grid summarises the alarm rule.}
    \label{fig:twobytwo}
\end{figure}

Existing approaches assess such progress indirectly through behaviour. They flag repetition, cycles, or a lack of novelty, or predict eventual failure from execution prefixes~\cite{george2026futile,pathak2017curiosity,jiang2025etd,setlur2025rewarding,huang2026prefixguard,baidya2026sparse}. However, behavioural signals are unreliable proxies for information acquisition (Fig.~\ref{fig:twobytwo}). For instance, repeated readings from a noisy source can continue to reduce uncertainty while appearing redundant. Conversely, a novel observation can concern a possibility already ruled out. Therefore, distinguishing productive observations from uninformative ones requires measuring what the incoming evidence actually reveals about the task answer, which may differ from what the agent itself extracts. Expected information gain provides a principled measure of this evidence~\cite{lindley1956measure,kirsch2021epig}. However, computing it during execution requires the posterior over the answer and a model of how observations depend on it, typically via an explicit observation likelihood, an interactive simulator, or designer-specified resolution rules~\cite{ivanova2021idad,panagopoulos2026model}. Such knowledge is often unavailable.

Our key insight is that completed episodes provide a built-in source of supervision, as their true answers are revealed in hindsight. To exploit this, we propose an external monitor, the \emph{resolver}, that learns to estimate the posterior over the task answer from logged observation histories. Crucially, it does so without requiring an explicit observation likelihood or labelled informational stalls. At each step, a sequential predictor updates the answer distribution, and the monitor accumulates the Kullback--Leibler (KL) divergence between successive predictions, known as Bayesian surprise~\cite{itti2009bayesian}, over a sliding window. It flags an informational stall whenever this cumulative score remains low while the answer is still open. Finally, the uncertainty gate is calibrated using hindsight answers, while the alarm threshold is set via identifiable null observations.

We evaluate the resolver in a controlled search task~\cite{chevalier2023minigrid}, where exact Bayesian beliefs provide a reference, and on recorded navigation trajectories with assigned targets~\cite{park2025ogbench}. Our results show that belief-change statistics sharing the same expected information gain are not interchangeable when monitoring individual executions. Even under exact beliefs, signed statistics such as entropy reduction and the true answer's log-probability gain cancel across conflicting observations and raise false alarms, whereas accumulated KL divergence avoids this failure mode. Using learned beliefs, our KL measure tracks exact expected information gain more closely than the signed statistics. While the answer remains open, it also ranks stalled windows above productive ones more accurately than the evaluated behavioural and rule-based monitors. However, alarm calibration remains a limitation, as thresholds set without stall annotations are conservative and miss some stalls, while errors in the learned belief can allow alarms to fire after the answer is settled.

\section{Related work}\label{sec:related}

\textbf{Monitoring agent execution.} Runtime monitors flag agent failures from repeated behaviour, such as futile cycles~\cite{george2026futile}, or predict eventual failure from execution prefixes~\cite{huang2026prefixguard,baidya2026sparse}. Novelty~\cite{pathak2017curiosity,jiang2025etd} and estimated progress~\cite{setlur2025rewarding} are designed as exploration bonuses and process rewards rather than monitors. However, these signals relate to the evidence an observation carries about the task only indirectly, through behaviour or outcome. In contrast, Dialogue Telemetry~\cite{panagopoulos2026dt} and Acquisition State Telemetry (AST)~\cite{panagopoulos2026model} monitor evidence acquisition through task-specific resolution measures declared by a designer, and T$^3$~\cite{zou2026t3} truncates uninformative rollouts during RL training with task-dependent rules. Like these approaches, we keep the declared task question, but we learn how observations bear on its answer from past outcomes while monitoring an agent with a fixed policy.

\textbf{Information gain and Bayesian surprise.} Information gain measures how an observation reduces uncertainty~\cite{lindley1956measure}, including uncertainty about a specified prediction target~\cite{kirsch2021epig}. The KL divergence between a prior and the posterior after an observation is known as Bayesian surprise~\cite{itti2009bayesian}. It has been used to monitor agents by flagging state transitions that deviate from those expected under a specified optimal policy~\cite{avila2014behavior,avila2015active}. Such monitors alarm on high surprise, whereas ours alarms on persistently low surprise, and its belief concerns a specified task answer that is still open rather than the agent's behaviour. Information-seeking RL uses information or prediction rewards to choose actions~\cite{houthooft2016vime,satsangi2020prediction}, and implicit Deep Adaptive Design trains experimental-design policies from simulator samples without a tractable likelihood~\cite{ivanova2021idad}. Gorle et al.~\cite{gorle2025quantifying} quantify information gain and redundancy in dialogue, and offline empowerment~\cite{garg2026empowerment} estimates task-independent control over future states from unlabelled trajectories. These works select actions, rely on a model or simulator, or measure task-independent control. By contrast, we use information about a specified answer to assess an agent without influencing its policy.

\textbf{Learning from hindsight outcomes.} Hindsight Experience Replay relabels achieved goals to train goal-conditioned policies~\cite{andrychowicz2017her}, and latent states revealed only in hindsight during training make learning in POMDPs sample-efficient~\cite{lee2023hindsight}. Ton et al.~\cite{ton2025cot} predict final answers from intermediate reasoning steps, estimate information gain through differences in cross-entropy, and use the change in the correct answer's probability to locate failed steps in LLM reasoning. Similarly, multi-turn LLM agents are trained with the same change as a turn-level reward~\cite{wang2026igpo,deng2026clarification}. Conditional answer distributions can also be learned without a generative observation model~\cite{singh2026marformer}. Dynamic feature selection learns, without a generative model of the features, a policy whose optimum maximises conditional mutual information with the label~\cite{covert2023learning}, or a value network that estimates this information by regressing on the reduction in prediction loss with the true label~\cite{gadgil2024estimating}. However, these methods select which observation to acquire next. Instead, our predictor is an amortised estimate of the task-answer posterior, related to neural posterior estimation~\cite{papamakarios2016fast}, but fitted to logged observation prefixes and revealed answers rather than to simulated parameter--observation pairs. Taken together, these works establish that task information can be estimated from learned conditional distributions. We ask which statistic of such distributions measures, retrospectively and during execution, whether the observations that actually occurred are still informative. The change in the correct answer's probability suits offline credit assignment, but runtime monitoring needs a statistic that uses the full predicted distribution, needs no answer at run time and does not cancel when evidence alternates.

\section{Problem formulation}\label{sec:prelim}

An external monitor observes the stream $x_1,x_2,\dots$ of an agent acting with a fixed policy without access to its internal state. Each step $x_t=(c_t,o_t)$ records the context $c_t$ in which an observation is obtained and its outcome $o_t$. The task has a fixed unknown discrete answer $Z\in\{1,\dots,K\}$, which a completed episode may record in hindsight. The observer's posterior after $t$ steps is $\bel_t=p(Z\mid x_{1:t})$, starting from a specified prior $\bel_0$. Throughout, information is measured in bits. We call $Z$ \emph{open} at step $t$ while it has not been revealed and $H(\bel_{t-1})>\eta_{\mathrm{open}}$, where $\eta_{\mathrm{open}}$ is a small entropy tolerance. We assume the task interface exposes whether the answer has been revealed, although the monitor does not observe the answer itself.

We assume that both the logging and the monitored agents choose the context of each observation using only what has been observed, so that the context carries no information about $Z$ beyond the history, $p(Z\mid x_{1:t-1},c_t)=\bel_{t-1}$. The agents may nonetheless be stochastic. Under this assumption, the expected information gain of step $t$ is the expected change in the observer's belief over the possible outcomes~\cite{lindley1956measure},
\begin{equation}
\begin{aligned}
\gexp_t &= I(Z;o_t\mid x_{1:t-1},c_t)\\
&= \E_{o_t\sim p(\cdot\mid x_{1:t-1},c_t)}\!\left[\KL(\bel_t\,\|\,\bel_{t-1})\right].
\end{aligned}
\label{eq:eig}
\end{equation}
It is zero when the outcome is independent of $Z$ given the history and context. Conversely, it is positive whenever the outcome still depends on $Z$, including a noisy source whose readings may contradict earlier ones. Importantly, it measures the information available to an external observer of the recorded observations, not what the agent itself assimilates.

\begin{definition}[Informational stall]\label{def:stall}
For a window length $W$ and a tolerance $\varepsilon>0$, the window $[t-W+1,t]$ is \emph{stalled} if $Z$ is open at step $t$, step $t$ does not reveal $Z$, and $\sum_{k=t-W+1}^{t}\gexp_k<\varepsilon$.
\end{definition}

\textbf{Problem.} We have only offline episodes $(x_{1:T},z^\ast)$ whose logs record the answer with no stall annotations and no likelihood $p(o_t\mid Z,x_{1:t-1},c_t)$. Our goal is a causal monitor that estimates information acquisition from $x_{1:t}$ alone and flags windows that meet Definition~\ref{def:stall}.

\section{The resolver monitor}\label{sec:method}

The resolver learns the answer posterior from logged episodes (Section~\ref{sec:learn}), measures information acquisition from successive predictions (Section~\ref{sec:read}), and raises alarms with thresholds set without stall labels (Section~\ref{sec:details}). This stall-label-free configuration is the proposed monitor, and calibration on stall labels serves only as a diagnostic comparison.

\subsection{Learning the posterior}\label{sec:learn}
The resolver $q_\theta(Z\mid x_{1:t})$ predicts the hindsight answer from each observation prefix. Let $u_t\in\{0,1\}$ mark the steps at which the answer is still unrevealed, with $u_t=1$ until the log reveals $Z$ and $u_t=0$ afterwards. We minimise the cross-entropy over these steps,
\begin{equation}
\mathcal L(\theta) = -\frac{\E_{\mathcal D}\big[\sum_t u_t\log q_\theta(z^\ast\mid x_{1:t})\big]}{\E_{\mathcal D}\big[\sum_t u_t\big]}.
\label{eq:loss}
\end{equation}
Because the logarithmic score is strictly proper, the minimiser over a sufficiently flexible model class is $p_{\mathcal D}(Z\mid x_{1:t})$. In other words, it is the answer distribution among unrevealed training prefixes from episodes that record their answer~\cite{gneiting2007strictly}. This distribution equals the observer's posterior $\bel_t$ if three conditions hold. (i)~Logged histories and answers are jointly distributed as in deployment. (ii)~The agents' choices use no information about $Z$ beyond the history, as assumed in Section~\ref{sec:prelim}. (iii)~Whether an episode reveals its answer is independent of $Z$ given the history. Notably, matching the distribution of histories alone is not enough. Thus we write $\hat\bel_t=q_\theta(\cdot\mid x_{1:t})$ for the learned belief and set $\hat\bel_0=\bel_0$. Any sequential conditional predictor can serve as the resolver.

\subsection{Measuring information from belief changes}\label{sec:read}

The monitor scores each observation by how much it moved the learned belief and, for $t\ge W$, sums the scores over the last $W$ steps,
\begin{equation} \ghat_t = \KL(\hat\bel_t \parallel \hat\bel_{t-1}) \quad \text{(bits)}, \qquad S_t = \sum_{k=t-W+1}^{t} \ghat_k. \end{equation}
The score $\ghat_t$ is the Bayesian surprise of observation $t$ under the learned belief~\cite{itti2009bayesian}. Three properties make it suitable for monitoring.
\begin{itemize}[leftmargin=1.2em,topsep=2pt,itemsep=2pt]
\item \emph{It estimates information gain.} When $\hat\bel=\bel$, then $\E[\ghat_t\mid x_{1:t-1},c_t]=\gexp_t$ by Eq.~\eqref{eq:eig}. Thus $S_t$ estimates the expected information of the window. Each $\ghat_t$, however, is a realised surprise, so within a single execution $S_t$ can differ from its expected reference, and how closely the two agree is measured empirically as fidelity (Section~\ref{sec:fidelity}). Moreover, summing over a window reduces sensitivity to shifts in update timing within that window.
\item \emph{It does not cancel.} Entropy reduction and the change in the true answer's log probability~\cite{ton2025cot} have the same conditional expectation $\gexp_t$ under exact beliefs (for the log gain, also taken over the answer), but they are signed, and their window sums telescope to the endpoints, with $m=t-W+1$,
\begin{align*}
\sum_{k=m}^{t}\big[H(\bel_{k-1})-H(\bel_k)\big]&=H(\bel_{m-1})-H(\bel_t),\\
\sum_{k=m}^{t}\log_2\frac{\bel_k(z^\ast)}{\bel_{k-1}(z^\ast)}&=\log_2\frac{\bel_t(z^\ast)}{\bel_{m-1}(z^\ast)}.
\end{align*}
Consequently, a belief that moves substantially and returns within the window scores near zero on both. Since $\ghat_t\ge0$, by contrast, every update adds to $S_t$. Other non-negative divergences, such as Jensen--Shannon divergence or total variation, also avoid cancellation, but their expectation is not the information gain.
\item \emph{It needs no answer at run time.} The divergence is the log gain averaged over the updated belief, $\ghat_t=\E_{z\sim\hat\bel_t}\big[\log_2\big(\hat\bel_t(z)/\hat\bel_{t-1}(z)\big)\big]$, thereby replacing the unknown answer with the belief that follows the observation.
\end{itemize}

\begin{algorithm}[t]
\caption{Resolver training, calibration and monitoring.}
\label{alg:monitor}
\small
\begin{algorithmic}[1]
\Function{Train}{$\mathcal D_{\mathrm{tr}},\mathcal D_{\mathrm{val}}$}
  \State Fit $q_\theta$ using Eq.~\eqref{eq:loss} on $\mathcal D_{\mathrm{tr}}$
  \State Stop early using $\mathcal D_{\mathrm{val}}$
  \State \Return frozen $q_\theta$
\EndFunction
\Function{Calibrate}{$q_\theta,\mathcal D_{\mathrm{val}}$}
  \State Compute beliefs and window scores $S_t$
  \State Choose the largest grid value $\delta$ with
  \Statex \hskip\algorithmicindent $\ge99\%$ top-answer accuracy at $H(\hat\bel_t)\le\delta$
  \State $\tau\gets$ 95th percentile of $S_t$ on null windows
  \State \Return $\delta,\tau$
\EndFunction
\Function{Monitor}{$x_1,x_2,\dots$}
  \State $\hat\bel_0\gets\bel_0$
  \For{$t=1,2,\dots$}
    \State $\hat\bel_t\gets q_\theta(\cdot\mid x_{1:t})$
    \State $\ghat_t\gets\KL(\hat\bel_t\|\hat\bel_{t-1})$
    \State $S_t\gets\sum_{k=\max(1,t-W+1)}^t\ghat_k$
    \State Set $\mathrm{alarm}_t$ true exactly when
    \Statex \hskip\dimexpr 2\algorithmicindent\relax $t\ge W$, $S_t<\tau$, $H(\hat\bel_t)>\delta$,
    \Statex \hskip\dimexpr 2\algorithmicindent\relax and $Z$ is unrevealed
    \State Emit $\mathrm{alarm}_t$
  \EndFor
\EndFunction
\end{algorithmic}
\end{algorithm}

\subsection{Deciding when to alarm}\label{sec:details}

The monitor alarms when $S_t$ falls below a threshold $\tau$ while $Z$ is unrevealed and the learned belief is still uncertain, $H(\hat\bel_t)>\delta$ (Algorithm~\ref{alg:monitor}). The entropy gate suppresses alarms when the learned belief indicates that the answer is settled. Both thresholds, moreover, are set on validation episodes without stall labels. The gate $\delta$ is the largest grid value where steps satisfying $H(\hat\bel_t)\le\delta$ reach $99\%$ top-1 hindsight accuracy. In turn, we set the threshold $\tau$ using \emph{null observations} whose outcomes are known to be independent of $Z$ given the context and history. A null observation need not be empty, since it can simply be an outcome that reveals nothing about the answer. Let $\mathcal N$ denote the set of validation windows containing only null observations. The threshold is then
\begin{equation*}
\tau=Q_{0.95}\big(\{S_t: [t-W+1,t]\in\mathcal N\}\big).
\end{equation*}
Thus, $\tau$ measures how much the learned belief drifts when nothing can be learned. Overall, our method relies on three sources of supervision. First, it uses logged histories with revealed answers to train the predictor. Second, it uses hindsight answers on validation episodes to set $\delta$. Third, it uses knowledge of which observations are null to set $\tau$. None of these requires stall annotations, although the final source relies on domain knowledge. In contrast, the diagnostic configuration selects $\delta$ and $\tau$ by optimising F1 on validation stall labels using the same learned predictor.

\section{Experimental setup}\label{sec:setup}

\textbf{HiddenKeyRooms.} A MiniGrid environment~\cite{chevalier2023minigrid} places a key in one of four rooms. The answer $Z$ is the key's room. The context $c_t$ is the agent's position and the room it senses, and the outcome $o_t$ is the sensor reading. It is deterministic in three rooms and correct with probability $q$ in the fourth (\emph{dim} room). Picking up the key reveals $Z$, and steps without a sensor reading are the null observations. Scripted agents cover the four cases in Fig.~\ref{fig:twobytwo}. Training and validation use $q\in\{0.7,0.8\}$, and test episodes add the unseen accuracies $q\in\{0.75,0.85\}$ and two unseen behaviours, oscillation and wandering in a ruled-out room. Each seed has $3{,}000$ training, $400$ validation and $600$ test episodes, and $99\%$ of training episodes reveal $Z$.

\textbf{OGBench mazes.} We replay recorded AntMaze and teleport-maze trajectories~\cite{park2025ogbench} by assigning a hidden target cell $Z$ after collection and applying the same sensor model, in which reaching the target reveals $Z$. Teleports, in particular, move the agent to novel positions independently of useful sensing. Targets are revealed in $60\%$ of AntMaze and $51\%$ of teleport-maze training episodes. In both testbeds, the observation model is available only to the evaluator.

\textbf{Resolver.} The resolver is a gated recurrent unit with $128$ hidden units~\cite{cho2014gru} and a softmax over the $K$ answers, trained with Adam (learning rate $3\cdot10^{-3}$, batch size $64$) and early stopping on validation cross-entropy. It receives the position, the room and the sensor reading, including the identity and reliability of the noisy source, but not the agent's actions. Implementation and testbed details are given in Appendices~\ref{s:implementation} and~\ref{s:protocol}.

\textbf{Monitors.} We compare the proposed stall-label-free resolver with revisit~\cite{george2026futile} and ETD-style novelty~\cite{jiang2025etd} monitors, which read behaviour, and AST with room-based resolution rules~\cite{panagopoulos2026model}, which reads declared task progress. Cycle, progress and failure-prediction monitors rank below these in HiddenKeyRooms (AUROC $0.57$--$0.66$) and are reported in Appendix~\ref{s:results}. In addition, a stall-label-calibrated resolver, which sets $\delta$ and $\tau$ by F1 on validation stall labels, provides a diagnostic comparison. None of these monitors receives the hidden answer or exact beliefs.

\textbf{Measures.} \emph{Fidelity} is the Spearman correlation between window sums of a statistic and exact expected information. \emph{AUROC} ranks stalled above productive windows while the exact evaluator considers $Z$ open, with $\eta_{\mathrm{open}}=0.01$ bits ($0.5$ is chance, $1$ perfect). Windows span $W=12$ steps in HiddenKeyRooms and $16$ decision steps in the mazes, with $\varepsilon=0.02$ bits. These values define the evaluation criterion and are chosen with knowledge of agent movement, so that efficient travel between rooms is not labelled a stall. Results are means over five seeds.

\section{Experiments}\label{sec:experiments}

\subsection{Which belief-change statistic measures information within an episode?}\label{sec:fidelity}

\begin{table}[!t]
\centering
\caption{Three belief-change statistics computed from the learned or the exact beliefs. \emph{Fidelity}: Spearman correlation of window sums with exact expected information. \emph{Contradicting FA}: false alarms on productive HiddenKeyRooms windows whose readings conflict. These thresholds are chosen by F1 on validation stall labels without the entropy gate, so the comparison isolates the statistic and does not evaluate the stall-label-free alarm. Mean $\pm$ standard deviation over five seeds.}
\label{tab:stat}
\footnotesize
\setlength{\tabcolsep}{3pt}
\resizebox{\columnwidth}{!}{%
\begin{tabular}{lcccccc}
\toprule
& & \multicolumn{4}{c}{HiddenKeyRooms} & AntMaze \\
\cmidrule(lr){3-6}\cmidrule(lr){7-7}
& needs & \multicolumn{2}{c}{Fidelity} & \multicolumn{2}{c}{Contradicting FA} & Fidelity \\
\cmidrule(lr){3-4}\cmidrule(lr){5-6}\cmidrule(lr){7-7}
Statistic & answer? & learned & exact & learned & exact & learned \\
\midrule
KL divergence & no & $\mathbf{0.83\pm.02}$ & 0.99 & $\mathbf{1\pm2\%}$ & 0\% & \textbf{0.78} \\
entropy reduction & no & $0.77\pm.01$ & 0.93 & $49\pm8\%$ & 85\% & 0.72 \\
log gain of true answer & yes & $0.60\pm.02$ & 0.91 & $80\pm6\%$ & 97\% & 0.47 \\
\bottomrule
\end{tabular}%
}
\end{table}

Signed statistics fail on conflicting evidence even when computed from exact beliefs (Table~\ref{tab:stat}). Entropy reduction and the true answer's log gain raise false alarms on $85\%$ and $97\%$ of productive windows whose readings conflict, against $0\%$ for KL. Since all three statistics have the same expectation, the failure lies in the statistic and not in learning. With learned beliefs, the rates are $49\%$, $80\%$ and $1\%$, and KL also tracks exact expected information most closely. On recorded AntMaze trajectories, KL again tracks exact information most closely ($0.78$, against $0.72$ and $0.47$). Among other non-negative statistics, Jensen--Shannon divergence ranks stalls and tracks exact information comparably (AUROC $0.964$ against $0.960$), but KL has the smallest error against exact information ($0.25$ against $0.33$ bits per window, Appendix~\ref{s:nonneg}).

\subsection{Does it separate stalling from repetition and novelty?}\label{sec:detection}

\begin{table}[!t]
\centering
\caption{Ranking of stalled above productive windows (AUROC, five seeds), over graded windows in which the exact evaluator considers the answer open. \emph{Repeated} and \emph{novel} split HiddenKeyRooms windows by whether at least half the positions were revisited. \emph{Teleport} restricts the teleport maze to windows that contain a teleport.}
\label{tab:main}
\footnotesize
\setlength{\tabcolsep}{3pt}
\begin{tabular}{lccccc}
\toprule
& \multicolumn{3}{c}{HiddenKeyRooms} & AntMaze & Teleport \\
\cmidrule(lr){2-4}
Monitor & all & repeated & novel & all & windows \\
\midrule
revisit & $0.724$ & 0.722 & 0.493 & 0.869 & 0.688 \\
ETD-style novelty & $0.837$ & 0.826 & 0.877 & 0.911 & 0.639 \\
AST, rooms & $0.905$ & 0.863 & 0.936 & 0.919 & 0.707 \\
\midrule
\textbf{resolver, stall-label-free} & $\mathbf{0.959}$ & \textbf{0.952} & \textbf{0.963} & \textbf{0.962} & \textbf{0.969} \\
\bottomrule
\end{tabular}
\end{table}

\begin{figure}[!ht]
\centering
\includegraphics[width=\linewidth]{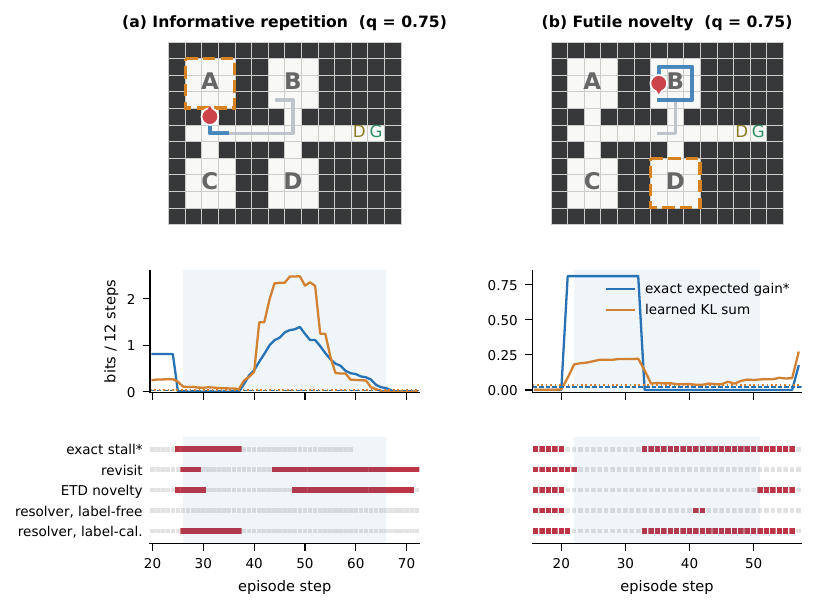}
\caption{Two HiddenKeyRooms test episodes. Each shows the longest segment of one behaviour that meets fixed conditions on exact information and revisit share, selected without monitor outputs (rule in Appendix~\ref{s:figures}). Curves are 12-step sums of exact expected information (blue, evaluator only$^\ast$) and of learned belief change (orange); rows below show stalled windows and each monitor's alarms. (a)~Repeated probing of the dim room. (b)~Wandering in a ruled-out room.}
\label{fig:pair}
\end{figure}

The revisit monitor performs at chance on novel windows (Table~\ref{tab:main}). Similarly, on teleport windows, both revisit and novelty monitors fall to $0.64$--$0.69$ AUROC. The stall-label-free resolver, by contrast, achieves $0.95$--$0.97$ across the five reported slices, exceeding the behavioural and rule-based monitors in each. This ordering holds across windows of $8$ to $20$ steps, over which the resolver's AUROC in HiddenKeyRooms ranges from $0.945$ to $0.964$, against $0.894$ to $0.915$ for AST. Whereas the revisit monitor's ranking depends on whether a window repeats positions, the resolver discriminates strongly in both repeated and novel windows ($0.952$ and $0.963$). Fig.~\ref{fig:pair} shows this contrast within single episodes, where behavioural monitors alarm while the agent is still learning from the dim room in (a) and miss the wandering in (b). The learned statistic falls in both stalls, and the stall-label-calibrated threshold covers them, whereas the stall-label-free threshold is conservative and fires only once in (b).

\subsection{How does the stall-label-free alarm perform at its operating point?}\label{sec:alarm}

The proposed alarm is conservative. At the fixed validation threshold, it detects $55\%$ of HiddenKeyRooms stalls at an overall false-alarm rate of $0.5\%$, and $0.3\%$ on informative probing windows. The gap is sharpest in the bottom-right case of Fig.~\ref{fig:twobytwo}, where the resolver detects $38\%$ of stalls during wandering in a ruled-out room, against $87\%$ for AST, despite ranking novel windows best. Similarly, it detects $50\%$ of stalled teleport windows that it ranks at $0.969$.

The calibration explains much of this gap. The threshold is set on windows without readings, and it detects $94\%$ of such stalls but only $36\%$ of stalls that contain uninformative readings, which still move the learned belief slightly. The stall-label-calibrated diagnostic, by comparison, reaches $87\%$ recall at $7\%$ false alarms. A comparison at matched false-alarm rates is given in Appendix~\ref{s:behaviour}.

Once the answer is settled, only the entropy gate can silence the alarm, and it reads the learned belief. The alarm fires on $14\%$ of settled windows in HiddenKeyRooms and $31\%$ in AntMaze, compared with $8\%$ and $1.5\%$ for AST, whose resolution rules are declared. The alarm thus misses most stalls whose readings still move the learned belief, and fires after the answer is settled more often than AST.

\section{Discussion and limitations}\label{sec:limitations}

Taken together, the results show that measuring informational progress and deciding when to raise an alarm are separate challenges. The exact-belief comparison and the ranking results show that the accumulated KL statistic distinguishes stalled from productive periods more reliably than the signed alternatives (Sections~\ref{sec:fidelity} and~\ref{sec:detection}). Turning that score into an alarm, however, depends on calibration, and this is where the proposed monitor remains limited (Section~\ref{sec:alarm}). The threshold is calibrated on identifiable null observations, but some uninformative readings still shift the learned belief enough to push a window above it. Detecting stalls that contain such readings without stall labels would therefore require calibration windows that include them, as well as knowledge of which readings carry no information about $Z$. A related limitation arises once the answer is settled. The entropy gate relies on the learned belief and inherits its errors, whereas AST uses declared resolution rules that do not depend on that belief.

The way stalls are defined also places a boundary on what the evaluation establishes. Definition~\ref{def:stall} is retrospective in that it labels a window according to the information carried by its observations, without considering whether the actions in that window were needed to reach useful evidence later. As a result, a window containing preparatory steps can be labelled as a stall under this definition, and both the window and its tolerance were set with knowledge of agent movement (Section~\ref{sec:setup}). Distinguishing preparation from stalling more generally requires assessing what information remains attainable, rather than only what has already arrived. The evaluation is also controlled in other respects. HiddenKeyRooms uses scripted behaviours, while the OGBench trajectories were recorded before targets and sensing were assigned. Finally, the learned belief matches the observer's posterior only under the conditions described in Section~\ref{sec:learn}. Naturally occurring logs may violate these conditions, for example if an agent uses privileged information about the answer or if answer revelation depends on the answer itself. In AntMaze, revelation varies across target cells, and adding simulator answers from every episode lowers the predictor's cross-entropy from $0.975$ to $0.887$ nats and changes ungated AUROC from $0.962$ to $0.971$ (Appendix~\ref{s:support}).

\section{Conclusion}\label{sec:conclusion}
In this paper, we examined how an external monitor can assess whether observations continue to provide information about a specified task answer when the observation model is unavailable. A sequential predictor trained on prefixes from completed episodes supplies the answer beliefs, and summing the KL divergence between successive beliefs preserves informational changes that signed net-change statistics can cancel. The exact-belief analysis shows that this cancellation is a property of the statistic, not a consequence of prediction error. In controlled search tasks and recorded navigation trajectories, the learned KL measure tracks exact expected information gain and ranks stalled windows above productive ones more accurately than the evaluated behavioural and rule-based monitors while the answer remains open. The results also expose a separate limitation. Calibrating the alarm threshold without stall annotations, using null-observation windows, yields a conservative threshold. Thus, some stalls are missed even when the underlying score ranks them correctly. Hindsight supervision provides an external measure of the information carried by observed evidence, while reliably converting that measure into alarms without stall annotations remains an open problem. 
Code is available at \url{https://github.com/dimipan/resolver-monitor.git}, project page at \url{https://dimipan.github.io/projects-pages-dimi/resolver/}.

\section*{Acknowledgment}
This work was funded by EPSRC iCASE with Thales UK (EP/X52475X/1).

\bibliographystyle{IEEEtran}
\bibliography{refs}

\clearpage
\onecolumn
\setcounter{table}{0}
\renewcommand{\thetable}{A\arabic{table}}
\renewcommand{\thesubsection}{A.\arabic{subsection}}
\renewcommand{\thesubsectiondis}{A.\arabic{subsection}}
\setcounter{subsection}{0}
\section*{Appendix}
\addcontentsline{toc}{section}{Appendix}
This appendix gives the implementation, the experimental protocol, the full results behind Tables~\ref{tab:stat} and~\ref{tab:main}, and the rule used to select the episodes of Fig.~\ref{fig:pair}.

\subsection{Implementation}\label{s:implementation}

The resolver is a gated recurrent unit with a single hidden layer of $128$ units~\cite{cho2014gru}, followed by a softmax over the $K$ answers. The prior $\bel_0$ is uniform in all testbeds, and $\hat\bel_0$ is set equal to it. We train it with Adam at a learning rate of $3\cdot10^{-3}$, a batch size of $64$ and gradient clipping at $1.0$, with early stopping on validation cross-entropy. The open-question entropy tolerance is $\eta_{\mathrm{open}}=0.01$ bits in all experiments. The uncertainty gate $\delta$ is chosen from $\{0, 0.02, 0.05, 0.1, 0.2, 0.3, 0.5, 0.75, 1\}$ bits by the rule of Section~\ref{sec:details}.

\subsection{Experimental protocol}\label{s:protocol}

\textbf{HiddenKeyRooms.} The environment is a $14\times11$ MiniGrid grid with four rooms off a corridor, a hidden key and a locked door to the goal. The key's room is drawn uniformly. Standing in a room or facing into it from its doorway yields a reading, and touching a room's centre reveals whether it holds the key. Episodes end at the goal or after $120$ steps. The scripted behaviours are belief-greedy \emph{search}, repeated doorway readings of the dim room (\emph{probe\_dim}), uninformative routines (\emph{recheck}, \emph{spin}, \emph{oscillate}, \emph{noop\_corridor}), exploration of an eliminated room (\emph{wander\_elim}) and a \emph{random} walk. \emph{Oscillate} and \emph{wander\_elim} appear only at test time. Training and validation use sensor accuracies $q\in\{0.7,0.8\}$, and the test data add the unseen levels $q\in\{0.75,0.85\}$. Each of five seeds has $3{,}000$ training, $400$ validation and $600$ test episodes, and $Z$ is revealed by key pickup in $99\%$ of training episodes. The window of $W=12$ steps is the shortest at which efficient travel between rooms is not labelled a stall.

\textbf{OGBench mazes.} We use \texttt{antmaze-}\allowbreak\texttt{medium-}\allowbreak\texttt{navigate}, a quadruped in a medium maze, and \texttt{pointmaze-}\allowbreak\texttt{teleport-}\allowbreak\texttt{navigate}, a point mass whose teleporters move it to random exits~\cite{park2025ogbench}. Each decision step aggregates $10$ environment steps. Four maze cells are candidate target locations. The reading is correct for three candidates and correct with probability $q$ for the most frequently visited one, and reaching a cell's centre reveals whether it holds the target. Training and validation split the dataset's $1{,}000$ training trajectories, with three target draws each. The $600$ test episodes of $100$ decision steps replay its $100$ validation trajectories with six draws. Targets are revealed in $60\%$ of AntMaze and $51\%$ of teleport-maze training episodes, at rates that differ across cells ($45$--$66\%$ and $27$--$60\%$). Sensor accuracies match HiddenKeyRooms, and the same behaviours occur in every split.

\textbf{Evaluation windows and monitor inputs.} HiddenKeyRooms uses $W=12$ steps and the OGBench mazes use $W=16$ decision steps, with $\varepsilon=0.02$ bits in both. The resolver receives position, room and sensor context, including the identity and reliability of the noisy source, without explicit action codes. The other monitors, in contrast, may also receive actions. The novelty and progress scores are adapted from exploration and process rewards by thresholding on validation data, as for the other monitors. Graded windows require the exact evaluator to consider the task answer open. AUROC is $0.5$ for chance ranking and $1$ for perfect ranking. Reported $\pm$ values denote the standard deviation across five seeds.

\textbf{Answer revelation.} Condition (ii) of Section~\ref{sec:learn} holds in both testbeds by construction, since scripted behaviours have no access to $Z$ and OGBench targets are assigned after collection. Unseen behaviours and sensor accuracies, by contrast, shift the test distribution. We assess sensitivity to condition (iii) by training on simulator answers from all episodes. In HiddenKeyRooms this changes little, because $99\%$ of training episodes reveal $Z$ (Appendix~\ref{s:ablations}). The informative test is therefore AntMaze, where only $60\%$ do (Table~\ref{tab:support}).

\subsection{Answer-predictor quality}\label{s:support}

\begin{table}[H]
\centering
\caption{Answer-predictor quality, means over five seeds ($\pm$: standard deviation across seeds). \emph{Cross entropy}: average negative log-probability of the true answer on open steps, in nats, where lower is better and the uniform prior over four answers gives $1.386$.}
\label{tab:support}
\small
\setlength{\tabcolsep}{4pt}
\begin{tabular}{@{}>{\raggedright\arraybackslash}p{0.52\linewidth}>{\raggedright\arraybackslash}p{0.44\linewidth}@{}}
\toprule
Measurement & Value \\
\midrule
HiddenKeyRooms cross entropy on open steps (exact posterior; uniform prior) & $0.860\pm0.019$ nats ($0.807$; $1.386$) \\
AntMaze cross entropy on open steps (exact posterior) & $0.975\pm0.038$ nats ($0.807$) \\
AntMaze, privileged simulator answers from all episodes & cross entropy $0.887$ nats; ungated AUROC $0.971$ vs $0.962$ \\
\bottomrule
\end{tabular}
\end{table}

\subsection{Full comparison of belief-change statistics}\label{s:nonneg}

Table~\ref{tab:statfull} extends Table~\ref{tab:stat} with the ranking of stalled above productive windows by each statistic.

\begin{table}[H]
\centering
\caption{Three per-step statistics computed from the same beliefs, mean $\pm$ standard deviation over five seeds. \emph{Needs $z^\ast$}: whether the statistic requires the true answer at run time. \emph{Learned}: computed from the resolver's beliefs. \emph{Exact}: computed from the exact posterior, available only to the evaluator. \emph{Fidelity}: Spearman correlation between window sums of the statistic and exact expected information over the same windows. \emph{AUROC}: how well low window sums rank stalled above productive graded windows ($0.5$ is chance). \emph{Contradicting FA}: share of the 1{,}142 productive windows per seed with conflicting readings on which the statistic raises an alarm, at thresholds chosen by F1 on validation stall labels without the entropy gate (lower is better). Windows span 12 steps in HiddenKeyRooms (HKR) and 16 decision steps in AntMaze.}
\label{tab:statfull}
\footnotesize
\setlength{\tabcolsep}{2.6pt}
\begin{tabular}{lccccccccc}
\toprule
& & \multicolumn{6}{c}{HKR} & \multicolumn{2}{c}{AntMaze} \\
\cmidrule(lr){3-8}\cmidrule(lr){9-10}
& needs & \multicolumn{2}{c}{Fidelity} & \multicolumn{2}{c}{AUROC} & \multicolumn{2}{c}{Contradicting FA} & Fidelity & AUROC \\
\cmidrule(lr){3-4}\cmidrule(lr){5-6}\cmidrule(lr){7-8}\cmidrule(lr){9-9}\cmidrule(lr){10-10}
Statistic per step & $z^\ast$ & learned & exact & learned & exact & learned & exact & learned & learned \\
\midrule
divergence $\KL(\bel_t\|\bel_{t-1})$ & no & $\mathbf{0.83\pm.02}$ & 0.99 & $\mathbf{0.960\pm.013}$ & 1.000 & $\mathbf{1\pm2\%}$ & 0\% & \textbf{0.78} & \textbf{0.962} \\
entropy reduction & no & $0.77\pm.01$ & 0.93 & $0.935\pm.008$ & 0.977 & $49\pm8\%$ & 85\% & 0.72 & 0.923 \\
log-gain $\log\frac{\bel_t(z^\ast)}{\bel_{t-1}(z^\ast)}$ & yes & $0.60\pm.02$ & 0.91 & $0.830\pm.009$ & 0.965 & $80\pm6\%$ & 97\% & 0.47 & 0.774 \\
\bottomrule
\end{tabular}
\end{table}

Table~\ref{tab:nonneg} compares KL divergence with other non-negative statistics, which also avoid cancellation but whose expectation is not the information gain. Jensen--Shannon divergence ranks stalls and tracks exact information comparably, whereas KL has the smallest error in bits against exact information.

\begin{table}[H]
\centering
\caption{Non-negative per-step statistics computed from the same beliefs, mean $\pm$ standard deviation over five seeds. Columns as in Table~\ref{tab:statfull}. \emph{Bits error}: mean absolute difference between the window sum of the statistic and exact expected information over the same graded windows, in bits. Total variation is unitless and has no bits error. Thresholds for contradicting FA are chosen by F1 on validation stall labels without the entropy gate. The comparison was specified before it was run. The KL row reproduces Table~\ref{tab:statfull}, except that exact fidelity here is computed from the stored single-precision posterior ($0.98$ against $0.99$).}
\label{tab:nonneg}
\footnotesize
\setlength{\tabcolsep}{2.2pt}
\begin{tabular}{lccccccccccc}
\toprule
& \multicolumn{8}{c}{HKR} & \multicolumn{3}{c}{AntMaze} \\
\cmidrule(lr){2-9}\cmidrule(lr){10-12}
& \multicolumn{2}{c}{Fidelity} & \multicolumn{2}{c}{AUROC} & \multicolumn{2}{c}{Contradicting FA} & \multicolumn{2}{c}{Bits error} & Fid. & AUROC & Bits \\
\cmidrule(lr){2-3}\cmidrule(lr){4-5}\cmidrule(lr){6-7}\cmidrule(lr){8-9}
Statistic per step & learned & exact & learned & exact & learned & exact & learned & exact & learned & learned & learned \\
\midrule
divergence $\KL(\bel_t\|\bel_{t-1})$ & $0.83\pm.02$ & 0.98 & $0.960\pm.013$ & 1.000 & $1\pm2\%$ & 0\% & $0.25\pm.01$ & 0.14 & 0.78 & 0.962 & 0.15 \\
Jensen--Shannon $\mathrm{JS}(\bel_t,\bel_{t-1})$ & $0.84\pm.02$ & 0.99 & $0.964\pm.012$ & 1.000 & $1\pm2\%$ & 0\% & $0.33\pm.01$ & 0.30 & 0.78 & 0.963 & 0.23 \\
total variation $\tfrac12\|\bel_t-\bel_{t-1}\|_1$ & $0.73\pm.02$ & 0.96 & $0.897\pm.014$ & 1.000 & $3\pm5\%$ & 0\% & -- & -- & 0.73 & 0.927 & -- \\
entropy change $|H(\bel_t)-H(\bel_{t-1})|$ & $0.77\pm.03$ & 0.96 & $0.927\pm.018$ & 1.000 & $6\pm7\%$ & 0\% & $0.33\pm.01$ & 0.18 & 0.67 & 0.893 & 0.33 \\
\bottomrule
\end{tabular}
\end{table}

\subsection{Full monitor comparisons}\label{s:results}

Tables~\ref{tab:mainfull} and~\ref{tab:ogbfull} extend Table~\ref{tab:main} with all evaluated monitors, privileged references, the label-calibrated diagnostic and alarm rates. Graded AUROC ranks windows by the gated score, so it depends on the entropy gate $\delta$ as well as on the statistic (Appendix~\ref{s:ablations}). The label-free and label-calibrated configurations choose $\delta$ by different rules, and their AUROCs can therefore differ although they share the same predictor. Table~\ref{tab:main} reports graded windows only, in which the exact evaluator considers the answer open. Over complete episodes, which include steps after the answer is settled, AST with the room binding ranks above the label-free resolver in AntMaze ($0.980$ against $0.960$), consistent with its lower rate of false alarms after resolution ($1.5\%$ against $31\%$).

\begin{table}[H]
\centering
\caption{HiddenKeyRooms, means over five seeds ($\pm$: standard deviation across seeds). \emph{AUROC}: ranking of stalled above productive windows ($0.5$ is chance), over all graded windows, over \emph{repeated} windows (at least half of the steps revisit an earlier pose) and over \emph{novel} windows (the rest). The remaining columns are alarm rates at the validation threshold. \emph{Probe FA}: alarms on productive windows of doorway probing, where every alarm is false. \emph{Wander R\,/\,FA}: share of stalled windows detected and share of productive windows alarmed while the agent wanders in an eliminated room, a behaviour that appears only in the test split. \emph{Complete-episode AUROC}: the same ranking over all windows of complete episodes. \emph{Settled FA}: alarms after $Z$ is resolved and before the key is collected. Lower FA and higher R are better. Bold: best deployable monitor per column. $^\ast$: privileged reference.}
\label{tab:mainfull}
\footnotesize
\setlength{\tabcolsep}{3.5pt}
\begin{tabular}{lccccccc}
\toprule
& \multicolumn{5}{c}{Detection (graded windows)} & \multicolumn{2}{c}{Complete episodes} \\
\cmidrule(lr){2-6}\cmidrule(lr){7-8}
Monitor & AUROC & repeated & novel & probe FA & wander R\,/\,FA & AUROC & settled FA \\
\midrule
revisit & $0.724\pm.007$ & 0.722 & 0.493 & 66\% & 0.09\,/\,2\% & 0.859 & 41\% \\
cycle & $0.655\pm.011$ & 0.587 & 0.426 & 85\% & 0.08\,/\,7\% & 0.837 & 42\% \\
ETD-style novelty & $0.837\pm.011$ & 0.826 & 0.877 & 38\% & 0.21\,/\,3\% & 0.902 & 36\% \\
progress (PAV-style) & $0.617\pm.024$ & 0.513 & 0.677 & 76\% & 0.98\,/\,98\% & 0.821 & 49\% \\
failure predictor & $0.567\pm.044$ & 0.504 & 0.557 & 100\% & 0.98\,/\,99\% & 0.793 & 89\% \\
AST, milestone & $0.902\pm.004$ & 0.860 & 0.933 & 16\% & 0.85\,/\,16\% & 0.914 & 50\% \\
AST, rooms & $0.905\pm.003$ & 0.863 & 0.936 & 17\% & 0.87\,/\,17\% & 0.960 & \textbf{8\%} \\
\midrule
AST, oracle binding$^\ast$ & $0.925\pm.003$ & 0.899 & 0.944 & 11\% & 0.87\,/\,15\% & 0.969 & 7\% \\
content-unit oracle$^\ast$ & $0.940\pm.004$ & 0.909 & 0.965 & 10\% & 0.96\,/\,4\% & 0.942 & 37\% \\
stall labels, same GRU$^\ast$ & $0.997\pm.001$ & 0.996 & 0.998 & 1\% & 0.97\,/\,4\% & 0.971 & 45\% \\
\midrule
\textbf{resolver, label-free} & $\mathbf{0.959\pm.012}$ & \textbf{0.952} & \textbf{0.963} & \textbf{0.3\%} & 0.38\,/\,\textbf{0.5\%} & $\mathbf{0.964\pm.018}$ & 14\% \\
\midrule
\multicolumn{8}{l}{\emph{Diagnostic using stall labels}} \\
resolver, label-calibrated & $0.947\pm.021$ & 0.943 & 0.942 & 6\% & 0.81\,/\,4\% & $0.977\pm.007$ & 5\% \\
\bottomrule
\end{tabular}
\end{table}

\begin{table}[H]
\centering
\caption{OGBench mazes with a hidden target, means over five seeds ($\pm$: standard deviation across seeds). AntMaze columns are defined as in Table~\ref{tab:mainfull}. \emph{Teleport windows}: graded windows of the teleport maze that contain a teleport, about 840 per seed. Their AUROC ranks stalled above productive teleport windows, and recall is the share of stalled teleport windows detected at the validation threshold. Bold: best deployable monitor per column. $^\ast$: privileged reference.}
\label{tab:ogbfull}
\footnotesize
\setlength{\tabcolsep}{4pt}
\begin{tabular}{lccccccc}
\toprule
& \multicolumn{5}{c}{AntMaze} & \multicolumn{2}{c}{Teleport windows} \\
\cmidrule(lr){2-6}\cmidrule(lr){7-8}
Monitor & AUROC & repeated & novel & episode AUROC & settled FA & AUROC & recall \\
\midrule
revisit & $0.869\pm.004$ & 0.859 & 0.691 & 0.928 & 69\% & 0.688 & 58\% \\
cycle & $0.759\pm.010$ & 0.744 & 0.516 & 0.894 & 98\% & 0.668 & 57\% \\
ETD-style novelty & $0.911\pm.008$ & 0.899 & 0.814 & 0.940 & 64\% & 0.639 & 47\% \\
failure predictor & $0.725\pm.024$ & 0.762 & 0.525 & 0.883 & 89\% & 0.627 & 57\% \\
AST, milestone & $0.906\pm.004$ & 0.851 & 0.862 & 0.922 & 81\% & 0.678 & \textbf{73\%} \\
AST, rooms & $0.919\pm.002$ & 0.884 & 0.876 & \textbf{0.980} & \textbf{1.5\%} & 0.707 & 71\% \\
\midrule
AST, oracle binding$^\ast$ & $0.929\pm.002$ & 0.916 & 0.888 & 0.982 & 1.4\% & -- & -- \\
content-unit oracle$^\ast$ & $0.933\pm.004$ & 0.894 & 0.897 & 0.941 & 47\% & 0.937 & 100\% \\
stall labels, same GRU$^\ast$ & $0.978\pm.002$ & 0.974 & 0.961 & 0.946 & 69\% & 0.979 & 96\% \\
\midrule
\textbf{resolver, label-free} & $\mathbf{0.962\pm.007}$ & \textbf{0.920} & \textbf{0.948} & $0.960\pm.014$ & 31\% & \textbf{0.969} & 50\% \\
\midrule
\multicolumn{8}{l}{\emph{Diagnostic using stall labels}} \\
resolver, label-calibrated & $0.957\pm.005$ & 0.923 & 0.938 & $0.968\pm.006$ & 29\% & 0.977 & 97\% \\
\bottomrule
\end{tabular}
\end{table}

\subsection{Gate, input and window ablations}\label{s:ablations}

In HiddenKeyRooms, entropy gates from $0$ to $0.5$ bits keep graded AUROC between $0.957$ and $0.960$, while false alarms after resolution fall from $49\%$ without a gate to $6\%$ at $0.5$ bits. A gate of $0.75$ bits suppresses $3\%$ of true stalls. Without the identity and accuracy of the noisy room in the input, cross entropy rises to $0.875$ nats, window fidelity falls to $0.81$ and AUROC to $0.948$. Adding the agent's actions to the resolver's input changes label-calibrated AUROC from $0.947$ to $0.945$. As a privileged control, training with simulator answers from every episode, including episodes that did not reveal their target, gives the same ungated AUROC, $0.960$, as training on episodes whose answers were revealed. Across windows of 8 to 20 steps, the resolver's AUROC ranges from $0.964$ to $0.945$, against $0.894$ to $0.915$ for AST.

\subsection{Stalls with readings and matched false-alarm rates}\label{s:behaviour}

The label-free resolver detects $94\%$ of stalled HiddenKeyRooms windows without readings and $36\%$ of stalled windows that contain readings. Its threshold is the 95th percentile of learned information on validation windows without readings, so windows of repeated uninformative readings play no part in setting it. Consequently, almost all of its missed stalls lie just above this threshold, and few are silenced by the entropy gate.

To compare monitors at equal cost, each other monitor keeps its validation threshold, and the resolver's threshold is set on the test split so that its false-alarm rate does not exceed that monitor's. This compares rankings at a common operating point and is not a deployable configuration. At these rates, the resolver detects $92\%$ of stalls against $82\%$ for AST, rooms, and $95$--$98\%$ against $72$--$73\%$ for revisit, cycle and ETD-style novelty. With the resolver's threshold chosen on validation instead, it detects $93\%$ against AST, rooms, at a test false-alarm rate of $13\%$. Averaged over seeds, the resolver detects at least as many stalls as AST, rooms, in every behaviour at the same false-alarm rate. On repeated readings of the dim room, however, it falls below AST, rooms, in one of five seeds (recall $0.67$--$0.75$ against $0.81$), where the learned belief keeps moving with each noisy reading after further readings have stopped changing the exact posterior.

\subsection{Selection of the episodes in Fig.~\ref{fig:pair}}\label{s:figures}

Maps reconstruct the logged movements and shading marks the selected behaviour. The maps show recorded positions rather than rendered camera frames. Each candidate is a continuous segment of one behaviour lasting at least 16 steps, in a test episode with $q\in\{0.75,0.85\}$, with the answer still open at its start. A \emph{probe\_dim} segment must carry at least $0.1$ bits of exact expected gain and have at least half its positions revisited. A \emph{wander\_elim} segment must carry at most $0.02$ bits and have a revisit share of at most $0.4$. The longest eligible segment starting after the first complete window is selected, without using monitor outputs. Window sums include the preceding $W$ steps, so a reading just before the segment can affect its beginning. The learned curve sums divergence after observed readings and the exact curve sums expected gain, so the two need not match within a single episode.

\end{document}